\documentclass{article}
\usepackage[a4paper,top=2.54cm,bottom=2.54cm,left=3.17cm,right=3.17cm,%
            includehead,includefoot]{geometry}

\usepackage{amsmath,amsfonts,amsthm}

\usepackage{graphicx}
\usepackage{xcolor}
\usepackage[numbers,square,sort&compress]{natbib}
\usepackage{hyperref}
\hypersetup{colorlinks,citecolor=blue,linkcolor=blue,breaklinks=true}

\usepackage{multirow,booktabs}
\usepackage{mathtools}
\usepackage{tikz}
\usetikzlibrary{arrows.meta, positioning, shadows}
\usepackage{algorithm}        
\usepackage{algpseudocode}    
\usepackage{enumitem}
\usepackage{authblk}

\usepackage{caption}
\allowdisplaybreaks
\newtheorem{theorem}{Theorem}[section]

\newcommand{\bbm}{\begin{bmatrix}}
\newcommand{\ebm}{\end{bmatrix}}

\DeclareMathOperator{\nnz}{nnz}
\newcommand{\supp}{\operatorname{supp}}

\newenvironment{keywords}{%
  \begin{quotation}\small\noindent\textbf{Key words. }\ignorespaces
}{\end{quotation}}

\newenvironment{MSCcodes}{%
  \begin{quotation}\small\noindent\textbf{MSC codes. }\ignorespaces
}{\end{quotation}}

\let\origparagraph\paragraph
\renewcommand{\paragraph}[1]{\origparagraph{#1.}}

\makeatletter
\providecommand{\theHALG@line}{\thealgorithm.\arabic{ALG@line}}
\makeatother

\begin{document}

\title{RL-SPAI: Algebraically Guided Reinforcement Learning for Sparse
Approximate Inverse Preconditioning%
\thanks{Authors are listed in alphabetical order by last name. This work was supported by the National Natural Science Foundation of
China, Grant No.~92370105.}}

\author[1]{Xiaofeng Guo}
\author[1,2]{Meiyue Shao}
\author[1]{Muzhi Song}
\affil[1]{School of Data Science, Fudan University, Shanghai 200433, China}
\affil[2]{Shanghai Key Laboratory for Contemporary Applied Mathematics, Fudan University, Shanghai 200433, China}

\date{}

\maketitle

\begin{abstract}
    Sparse approximate inverse (SPAI) preconditioners are attractive for accelerating the convergence of Krylov subspace methods on large-scale unstructured sparse linear systems.
    We propose IBEX-SPAI, a purely algebraic dynamic SPAI algorithm that combines adaptive nonzero allocation with exact residual-reduction evaluation, replacing the Grote--Huckle approximation at negligible extra cost.
    However, it still relies on greedy pattern augmentation and lacks a sequence-level perspective.
    To overcome this limitation, we propose the RL-SPAI framework, which integrates reinforcement learning into SPAI construction and uses algebraic information to keep the search space tractable.
    Experiments with multiple Krylov solvers on unstructured sparse matrices of orders $10^3$--$10^7$ from the SuiteSparse Matrix Collection show that IBEX-SPAI outperforms the Grote--Huckle method at comparable or lower setup cost.
    Moreover, preconditioners constructed by RL-SPAI with Proximal Policy Optimization deliver stronger performance than both classical algebraic and graph neural network methods.
\end{abstract}

\begin{keywords}
    Sparse approximate inverse, preconditioning, Krylov subspace methods, reinforcement learning, sparse linear systems
\end{keywords}

\begin{MSCcodes}
    65F08, 65F10, 65F50, 68T05
\end{MSCcodes}

\section{Introduction}
We consider the problem of solving the linear system
\[
    Ax = b,
\]
where $x, b \in \mathbb{C}^n$ and $A \in \mathbb{C}^{n \times n}$ is a large, sparse, nonsingular, unstructured, and ill-conditioned matrix.
For large-scale problems, direct solvers become prohibitively expensive in both computational cost and memory requirements~\cite{davis2006direct}, making Krylov subspace methods such as GMRES and BiCGSTAB~\cite{saad2003iterative} more practical choices.
Because their convergence depends heavily on the spectral properties of~$A$, Krylov methods are typically paired with a right preconditioner $M \approx A^{-1}$ to solve $AMy = b$ with $x = My$.

Among traditional preconditioning techniques~\cite{2002_Benzi_PreconditioningSurvey}, algebraic multigrid (AMG) excels on elliptic PDE problems~\cite{2001_Stuben_AMGReview} but can lose reliability on general unstructured matrices~\cite{2002_Benzi_PreconditioningSurvey,2026_Zhang_GNNMultilevelPrecond}.
Incomplete LU (ILU)~\cite{li2011supernodal,saad1994ilut} and factorized approximate inverses~\cite{1998_BenziTuma_FactorizedApproxInverseAINV} apply more broadly, but both can suffer from small-pivot breakdowns and limited parallelism during construction, while ILU is further bottlenecked at application time by two sparse triangular solves~\cite{2002_Benzi_PreconditioningSurvey,1998_ChowSaad_ApproxInversePreconditioner}.

More recently, machine learning approaches based on graph neural networks (GNNs) have also been explored for preconditioner design~\cite{2025_Moore_GNNsLinearAlgebra}, including the graph neural preconditioner (GNP)~\cite{2025_Chen_GNP} and the graph neural multilevel preconditioner (GMP)~\cite{2026_Zhang_GNNMultilevelPrecond} for general unstructured systems.
Despite the natural alignment between GNNs and sparse matrix topologies, retaining intermediate activations for backpropagation requires substantial memory and limits their applicability to large sparse systems, while neural inference introduces significant latency at application time.

By contrast, sparse approximate inverse (SPAI) preconditioners based on Frobenius-norm minimization are breakdown-free, inherently parallel to construct, and require only sparse matrix--vector multiplication (SpMV) to apply~\cite{2002_Benzi_PreconditioningSurvey,1999_BenziTuma_ComparativeStudySPAI}.
Moreover, modern parallel MPI and GPU implementations~\cite{1999_BarnardBernardoSimon_MPIimplementationSPAI,2013_Dehnavi_GSAI,2021_GaoChenHe_GSPAIAdaptive,2022_GaoChuWuWangHe_GDSPAI,2012_LukashRuppSelberherr_ViennaCL-SPAI} together with mixed-precision arithmetic~\cite{2023_Carson_MPSPAI,2023_Chu_MixedPrecisionSPAI} have substantially alleviated their setup overhead.
SPAI constructs a sparse matrix~$M$ by minimizing $\|I - AM\|_{\mathsf{F}}^2$. Owing to the Frobenius norm, this minimization problem decouples into $n$ independent columnwise subproblems,
\begin{equation}\label{eq:subproblems}
    \min_{\supp(m_k)\subseteq\mathcal{J}_k}
    \|e_k - Am_k\|_2^2,
    \quad k = 1, \dots, n,
\end{equation}
where $m_k$ and $e_k$ denote the $k$th columns of $M$ and $I$, respectively, $\supp(m_k)$ denotes the support (set of nonzero entry indices) of~$m_k$, and $\mathcal{J}_k$ specifies the allowed nonzero positions in~$m_k$.
The sparsity patterns $\{\mathcal{J}_k\}_{k=1}^n$ are determined either a priori (static SPAI)~\cite{2000_Chow_APrioriPatternSPAI,1999_Huckle_ApproxSparsityPatternSPAI} or adaptively during the construction process (dynamic SPAI)~\cite{1992_CosgroveDiazGriewank_ApproxInverse,1998_GouldScott_AdaptiveSPAI,1997_GroteHuckle_ParallelSPAI}.
In this paper, we focus on dynamic SPAI, which is generally more robust on unstructured matrices~\cite{2002_Benzi_PreconditioningSurvey}.

In practice, constraints on the storage and application cost of~$M$ can be abstracted as a global nonzero budget,
\[
    \nnz(M) \le N,
\]
where $\nnz(\cdot)$ denotes the number of nonzero entries of a matrix.
Under this budget, constructing a dynamic SPAI preconditioner involves three steps: (i)~allocating a fill-in limit for each column, (ii)~sequentially determining the sparsity pattern $\mathcal{J}_k$ within that limit, and (iii)~computing the numerical entries of $m_k$.
Once $\mathcal{J}_k$ is determined, step~(iii) reduces to a small least-squares problem at low cost, so the main challenges lie in steps~(i) and~(ii).
In step~(i), conventional dynamic SPAI methods typically impose a fixed, uniform fill-in limit on every column regardless of its difficulty, leaving harder subproblems with an insufficient budget while easier ones receive more than they need.
In step~(ii), they iteratively augment $\mathcal{J}_k$ by selecting candidates that maximize the single-step reduction in $\|e_k - Am_k\|_2$. Since evaluating this reduction exactly via the Gould--Scott criterion~\cite{1998_GouldScott_AdaptiveSPAI} is computationally expensive, most implementations rely on the less accurate Grote--Huckle approximation~\cite{1997_GroteHuckle_ParallelSPAI}.
More fundamentally, any single-step strategy is inherently greedy, as it selects each entry solely for immediate residual reduction and ignores the effect on subsequent augmentations.
This motivates us to view dynamic sparsity-pattern construction as a sequential decision-making problem.

Reinforcement learning (RL), a general paradigm for sequential decision making, has achieved remarkable success across domains ranging from board games~\cite{schrittwieser2020mastering,silver2016mastering,silver2018general,silver2017mastering} and matrix multiplication~\cite{AlphaTensor2022} to large language models~\cite{guo2025deepseek,ouyang2022training}, inspiring us to introduce RL into dynamic SPAI construction.
Directly applying RL to large sparse systems, however, faces a prohibitively large action space and high state-representation overhead, as analyzed in Section~\ref{challenges RL}.

\begin{figure}[t!]
    \centering
    \includegraphics[width=\linewidth]{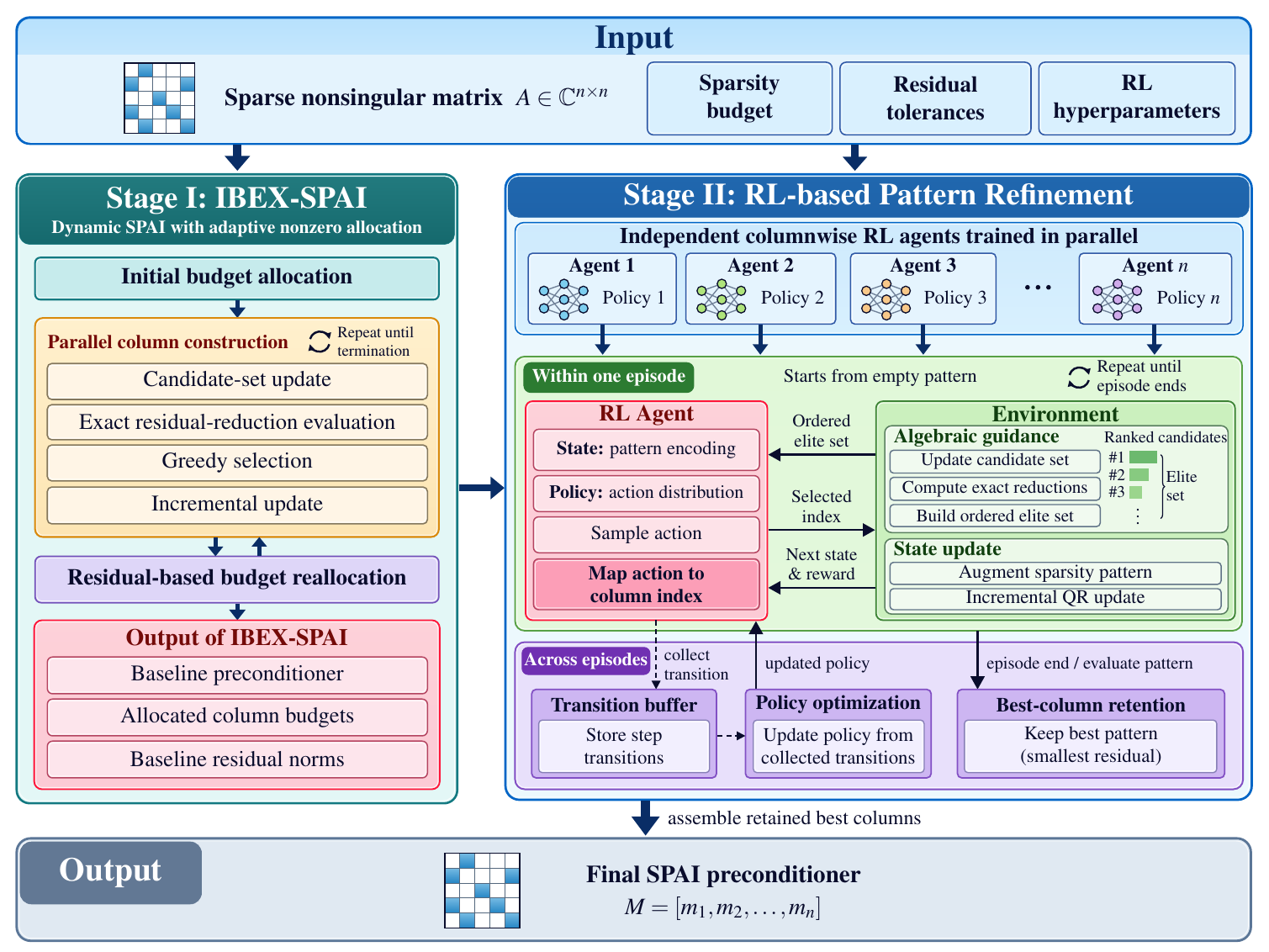}
    \caption{Overview of the two-stage RL-SPAI framework. Stage~I (IBEX-SPAI) constructs a learning-free baseline preconditioner and adaptively allocates columnwise nonzero limits under the global budget. Stage~II refines each column in parallel using algebraically guided RL agents over a compact elite set, retaining the best pattern (safeguarded by Stage~I) to assemble~$M$.}
    \label{fig:rl_spai_flowchart}
\end{figure}

To address these challenges, we propose a purely algebraic dynamic SPAI algorithm (IBEX-SPAI) and a two-stage RL framework (RL-SPAI), as illustrated in Figure~\ref{fig:rl_spai_flowchart}.
Specifically, IBEX-SPAI exploits the incremental QR structure to reduce the dominant candidate-evaluation cost of the Gould--Scott exact criterion from a BLAS-3 matrix--matrix product to a single BLAS-2 matrix--vector product, matching the Grote--Huckle approximation with modest storage overhead.
It further replaces uniform fill-in limits with an adaptive allocation strategy that redistributes unused nonzeros from early-converged columns to unconverged ones, providing harder subproblems with greater potential for subsequent RL refinement.
Safeguarded by IBEX-SPAI, RL-SPAI combines algebraic guidance with RL, using the former to restrict the action space and the latter to optimize pattern augmentations beyond greedy heuristics. Moreover, the framework is decoupled from any specific RL algorithm, allowing future advances in RL to directly yield stronger preconditioners.

The remainder of this paper is organized as follows.
Section~\ref{sec:preliminaries} reviews SPAI and RL preliminaries and analyzes the challenges of applying RL directly to SPAI construction.
Sections~\ref{sec:ibex_spai} and~\ref{sec:methods} present IBEX-SPAI and the two-stage RL-SPAI framework, respectively.
Section~\ref{sec: experiments} reports comprehensive numerical experiments, and Section~\ref{sec:conclusion} concludes the paper and outlines future work.

\section{Preliminaries}\label{sec:preliminaries}
In this section, we briefly outline the essential mathematical and algorithmic foundations of our work. We first review the standard framework of sparse approximate inverse (SPAI) preconditioners in Section~\ref{sec:spai} and the fundamentals of reinforcement learning (RL) formulated as a Markov decision process (MDP) in Section~\ref{sec:rl}. Subsequently, we explain the computational challenges of directly applying RL to construct preconditioners in Section~\ref{challenges RL}.
\subsection{Sparse Approximate Inverse (SPAI) Preconditioners}\label{sec:spai}
To facilitate the subsequent discussions, we first introduce several necessary notations regarding matrix partitioning and index sets. Let $\mathcal{J}_k$ and $\mathcal{I}_k$ be subsets of the index set $\{1, \dots, n\}$. We adopt the MATLAB-like colon notation, where $A(:, \mathcal{J}_k)$ denotes the submatrix consisting of the columns of $A$ indexed by $\mathcal{J}_k$, and $A(\mathcal{I}_k, :)$ denotes the submatrix consisting of the rows of $A$ indexed by $\mathcal{I}_k$. Accordingly, $A(\mathcal{I}_k, \mathcal{J}_k)$ represents the submatrix formed by the intersection of the rows in $\mathcal{I}_k$ and the columns in $\mathcal{J}_k$. 
For a given column index set $\mathcal{J}_k$, a row index set $\mathcal{I}_k$ is called the \textit{shadow} of $\mathcal{J}_k$ if
\begin{equation}\label{shadow}
    \mathcal{I}_k = \{k\} \cup \biggl\{ i \in \{1, \dots, n\} : \sum_{j \in \mathcal{J}_k} |A_{i,j}| \neq 0 \biggr\},
\end{equation}
which contains all nonzero row indices of $A(:,\mathcal{J}_k)$ together with the index $k$, ensuring that the support of $e_k$ is included. Finally, it should be noted that, in this paper, the notation $|\cdot|$ is used to denote the cardinality for a set, while it represents the modulus for a scalar in $\mathbb{C}$.

\subsubsection{Static SPAI}

For static SPAI methods, where the allowable sparsity pattern~$\mathcal{J}_k$ of each column~$m_k$ is prescribed a priori, the sparsity constraints can be elegantly decoupled~\cite{2000_Chow_APrioriPatternSPAI,1999_Huckle_ApproxSparsityPatternSPAI}. Specifically, by restricting the system to the shadow $\mathcal{I}_k$, the $n$-dimensional constrained optimization reduces to a lower-dimensional unconstrained one,
\begin{equation}\label{static_pro}
    \min_{\supp(m_k)\subseteq\mathcal{J}_k} \|e_k - Am_k\|_2^2 = \min_{\hat{m}_k \in \mathbb{C}^{|\mathcal{J}_k|}} \|\hat{e}_k - \hat{A}^{(k)}\hat{m}_k\|_2^2,
\end{equation}
where~$\hat{m}_k=m_k(\mathcal{J}_k,:)$
and~$\hat{e}_k=e_k(\mathcal{I}_k,:)$
denote the restrictions of~$m_k$ and~$e_k$ to the corresponding index sets, respectively. Furthermore, $\hat{A}^{(k)} = A(\mathcal{I}_k, \mathcal{J}_k) \in \mathbb{C}^{|\mathcal{I}_k| \times |\mathcal{J}_k|}$ is the corresponding reduced submatrix extracted from $A$. It is worth pointing out that $|\mathcal{I}_k| \ge |\mathcal{J}_k|$ always holds owing to the nonsingularity of $A$. To solve~\eqref{static_pro}, it suffices to perform a reduced QR decomposition on the submatrix $\hat{A}^{(k)}$,
\begin{equation*}
    \hat{A}^{(k)} = \hat{Q}^{(k)} R^{(k)},
\end{equation*}
where $\hat{Q}^{(k)} \in \mathbb{C}^{|\mathcal{I}_k| \times |\mathcal{J}_k|}$ has orthonormal columns and $R^{(k)} \in \mathbb{C}^{|\mathcal{J}_k| \times |\mathcal{J}_k|}$ is an upper triangular matrix. Then the nonzero segment of the optimal solution \(m_k^{\mathsf{opt}}\) can be obtained by
\begin{equation}\label{eq: solve m}
    \hat{m}_{k}^{\mathsf{opt}} = (R^{(k)})^{-1} (\hat{Q}^{(k)})^{\mathsf{H}} \hat{e}_k.
\end{equation}
Meanwhile, the restriction of the corresponding
residual~$s_k^{\mathsf{opt}}=e_k-Am_k^{\mathsf{opt}}$
to $\mathcal{I}_k$ can be expressed as
\begin{equation}\label{eq:res_vec}
    \hat{s}_{k}^{\mathsf{opt}} = \hat{e}_k - \hat{A}^{(k)} \hat{m}_{k}^{\mathsf{opt}} = \hat{e}_{k} - \hat{Q}^{(k)} (\hat{Q}^{(k)})^{\mathsf{H}} \hat{e}_k
\end{equation}
with squared norm
\begin{equation}\label{res_norm1}
    \|s_{k}^{\mathsf{opt}}\|_2^2 = \|\hat{s}_{k}^{\mathsf{opt}}\|_2^2 = \|\hat{e}_k\|_2^2 - \|(\hat{Q}^{(k)})^{\mathsf{H}} \hat{e}_k\|_2^2.
\end{equation}
The complete static SPAI algorithm is outlined in Algorithm~\ref{alg:static_spai}.
\begin{algorithm}[t!]
\caption{Static SPAI Construction}
\label{alg:static_spai}
\begin{algorithmic}[1]
\Require Sparse nonsingular matrix~$A \in \mathbb{C}^{n \times n}$, and a predefined columnwise sparsity pattern $\mathcal{J}_k$ for each $k = 1, \dots, n$.
\Ensure SPAI preconditioner $M \in \mathbb{C}^{n \times n}$.

\For{$k = 1$ to $n$ in parallel}
    \State Determine \(\mathcal I_k\) from \(\mathcal J_k\) by~\eqref{shadow}.
    
    \State Extract $\hat{e}_k = e_k(\mathcal{I}_k, :)$ and the submatrix $\hat{A}^{(k)} = A(\mathcal{I}_k, \mathcal{J}_k)$.
    
    \State Compute the reduced QR factorization, $\hat{A}^{(k)} = \hat{Q}^{(k)} R^{(k)}$.
    
    \State Solve the upper triangular system and obtain $\hat{m}_{k}^{\mathsf{opt}}$ by~\eqref{eq: solve m}.
    
    \State Construct $m_{k}^{\mathsf{opt}}$ with $\hat{m}_{k}^{\mathsf{opt}}$.
\EndFor

\State Assemble the final preconditioner: $M = [m_{1}^{\mathsf{opt}}, m_{2}^{\mathsf{opt}}, \dotsc, m_{n}^{\mathsf{opt}}]$.
\State \Return $M$
\end{algorithmic}
\end{algorithm}

\subsubsection{Dynamic SPAI}

Unlike static SPAI, dynamic SPAI~\cite{1992_CosgroveDiazGriewank_ApproxInverse,1998_GouldScott_AdaptiveSPAI,1997_GroteHuckle_ParallelSPAI} starts from an initial sparsity pattern and progressively augments it by selecting new positions according to residual-reduction criteria.
Subsequent studies have further explored alternative pattern-construction strategies~\cite{2017_JiaKang_RSAI,2009_JiaZhu_PSAI}, dropping criteria~\cite{2013_JiaZhang_RobustDroppingCriteria}, and multilevel extensions for irregular and ill-conditioned systems~\cite{2006_ChenHughes_TwoLevelSPAI,2019_JiaKang_TransformationForSAI,2013_JiaZhang_IrregularSparsePreconditioning}.
In the remainder of this subsection, we review only the core components of the classical dynamic SPAI framework~\cite{1998_GouldScott_AdaptiveSPAI,1997_GroteHuckle_ParallelSPAI}.

Algorithm~\ref{alg:dynamic_spai} summarizes the complete procedure.
Owing to the columnwise decomposition in~\eqref{eq:subproblems}, it suffices to detail the $t$th augmentation step~($t \ge 1$) for column~$m_k$.
Extending the static SPAI notation to step~$t$ (starting from~$\mathcal{J}_k^{(0)}$), we denote the current pattern, shadow, reduced QR factorization, and optimal residual (with its restriction to~$\mathcal{I}_k^{(t-1)}$) at the beginning of step~$t$ by $\mathcal{J}_k^{(t-1)}$, $\mathcal{I}_k^{(t-1)}$, $\hat{A}^{(k,t-1)} = \hat{Q}^{(k,t-1)} R^{(k,t-1)}$, $s_k^{(t-1)}$, and $\hat{s}_k^{(t-1)}$, respectively.

\begin{algorithm}[t!]
    \caption{Dynamic SPAI Construction}
    \label{alg:dynamic_spai}
    \begin{algorithmic}[1]
    \Require Sparse nonsingular matrix~$A \in \mathbb{C}^{n \times n}$, convergence threshold~$\epsilon$, initial columnwise sparsity pattern~$\mathcal{J}_{k}^{(0)}$, and maximum fill-in limit~$N_k$ for each $k=1,\dots,n$.
    \Ensure SPAI preconditioner~$M \in \mathbb{C}^{n \times n}$.
    \For{$k = 1$ to $n$ in parallel}
        \State Initialize $\mathcal{I}_{k}^{(0)}$ by~\eqref{shadow}, extract $\hat{e}_{k}^{(0)}$ and $\hat{A}^{(k,0)}$, and compute $\hat{A}^{(k,0)} = \hat{Q}^{(k,0)} R^{(k,0)}$.
        \State Compute $\hat{s}_k^{(0)}$ and $\|s_k^{(0)}\|_2$ by~\eqref{eq:res_vec} and~\eqref{res_norm1}, and set $t \leftarrow 1$.
        \While{$|\mathcal{J}_{k}^{(t-1)}| < N_k$ \textbf{and} $\|s_{k}^{(t-1)}\|_2 > \epsilon$}
            \State Determine the candidate column set $\tilde{\mathcal{J}}_{k}^{(t)}$ by~\eqref{eq: candidates}.
            \State Select a new column $j_t \in \tilde{\mathcal{J}}_{k}^{(t)}$ according to~\eqref{eq:exact_reduction}, \eqref{eq:approx_reduction}, or other criteria.
            \State Update the sparsity pattern $\mathcal{J}_{k}^{(t)} \leftarrow \mathcal{J}_{k}^{(t-1)} \cup \{j_t\}$.
            \State Update the shadow $\mathcal{I}_{k}^{(t)} \leftarrow \mathcal{I}_{k}^{(t-1)} \cup \tilde{\mathcal{I}}_{k}^{(t)}$, where $\tilde{\mathcal{I}}_{k}^{(t)} = \{i \notin \mathcal{I}_{k}^{(t-1)} : A_{i,j_t} \neq 0\}$.
            \State Extract $\hat{e}_{k}^{(t)}$ and incrementally update $\hat{Q}^{(k,t)}$ and $R^{(k,t)}$ by~\eqref{qr_update}.
            \State Compute the updated restricted residual $\hat{s}_{k}^{(t)}$ and $\|s_{k}^{(t)}\|_2$.
            \State $t \leftarrow t + 1$.
        \EndWhile
        \State Solve for $\hat{m}_{k}$ using the final QR factors as in~\eqref{eq: solve m}.
        \State Construct $m_{k}$ by embedding $\hat{m}_{k}$ into the positions $\mathcal{J}_{k}^{(t-1)}$.
    \EndFor
    \State Assemble $M = [m_{1}, m_{2},\dotsc, m_{n}]$.
    \State \Return $M$
    \end{algorithmic}
\end{algorithm}

\paragraph{Candidate Set Construction}
To capture all indices capable of strictly reducing the residual norm at step~$t$, the candidate set collects all unselected columns whose support overlaps the current shadow~$\mathcal{I}_k^{(t-1)}$,
\begin{equation}\label{eq: candidates}
    \tilde{\mathcal{J}}_{k}^{(t)}
    =
    \biggl\{
    j \notin \mathcal{J}_{k}^{(t-1)} :
    \sum_{i \in \mathcal{I}_{k}^{(t-1)}}
    |A_{i,j}| \neq 0
    \biggr\}.
\end{equation}
Indeed, because $s_k^{(t-1)}$ is supported on $\mathcal{I}_k^{(t-1)}$ by~\eqref{shadow}, any $j \notin \tilde{\mathcal{J}}_k^{(t)} \cup \mathcal{J}_k^{(t-1)}$ satisfies $(s_k^{(t-1)})^{\mathsf{H}} A e_j = 0$, leaving $s_k^{(t-1)}$ orthogonal to the augmented column space and the optimal residual norm unchanged.

\paragraph{Residual-Reduction Criteria}
As established by Gould and Scott~\cite{1998_GouldScott_AdaptiveSPAI}, the exact residual reduction achieved by adding a single index $j \in \tilde{\mathcal{J}}_{k}^{(t)}$ is
\begin{equation}\label{eq:exact_reduction}
    \sigma^{+j} = \|s_{k}^{(t-1)}\|_2^2 - \min_{\supp(m)\subseteq \mathcal{J}_{k}^{(t-1)}\cup\{j\}} \|e_k - A m\|_2^2 = \frac{|(s_{k}^{(t-1)})^{\mathsf{H}} A e_j|^2}{\|A e_j\|_2^2 - \|({Q}^{(k,t-1)})^{\mathsf{H}} A e_j\|_2^2},
\end{equation}
where ${Q}^{(k,t-1)} \in \mathbb{C}^{n\times |\mathcal{J}_k^{(t-1)}|}$ is the zero-padded form of $\hat {Q}^{(k,t-1)}$, i.e., \(A(:,\mathcal{J}_{k}^{(t-1)})={Q}^{(k,t-1)}R^{(k,t-1)}\).
When evaluating the exact reduction~\eqref{eq:exact_reduction} across the entire candidate set, the computational cost is dominated by two operations:
\begin{enumerate}[label=(\alph*), ref=(\alph*)]
    \item\label{part:a} a GEMV (BLAS-2) operation, $(\hat{s}_{k}^{(t-1)})^{\mathsf{H}} A(\mathcal{I}_{k}^{(t-1)}, \tilde{\mathcal{J}}_{k}^{(t)})$;
    \item\label{part:b} a GEMM (BLAS-3) operation, $(\hat{Q}^{(k,t-1)})^{\mathsf{H}} A(\mathcal{I}_{k}^{(t-1)}, \tilde{\mathcal{J}}_{k}^{(t)})$.
\end{enumerate}
Because the BLAS-3 operation in part~\ref{part:b} is generally considered computationally expensive~\cite{1998_GouldScott_AdaptiveSPAI,1998_Huckle_EfficientSPAI}, most subsequent dynamic SPAI studies and parallel implementations~\cite{1999_BarnardBernardoSimon_MPIimplementationSPAI,2023_Carson_MPSPAI,2022_GaoChuWuWangHe_GDSPAI,2012_LukashRuppSelberherr_ViennaCL-SPAI} adopt the approximate residual-reduction criterion of Grote and Huckle~\cite{1997_GroteHuckle_ParallelSPAI},
\begin{equation}\label{eq:approx_reduction}
    \tilde{\sigma}^{+j} = \|s_{k}^{(t-1)}\|_2^2 - \min_{\xi \in \mathbb{C}} \|s_k^{(t-1)} - \xi A e_j\|_2^2 = \frac{|(s_{k}^{(t-1)})^{\mathsf{H}} A e_j|^2}{\|A e_j\|_2^2},
\end{equation}
for $j\in\tilde{\mathcal{J}}_{k}^{(t)}$, which requires only the BLAS-2 operation in part~\ref{part:a} at each step.

\paragraph{Pattern Augmentation and QR Update}
Once the selected index $j_t \in \tilde{\mathcal{J}}_k^{(t)}$ and its newly introduced shadow rows $\tilde{\mathcal{I}}_k^{(t)}$ are appended (Algorithm~\ref{alg:dynamic_spai}), the reduced QR factorization of the expanded submatrix $\hat{A}^{(k,t)} = A(\mathcal{I}_k^{(t)}, \mathcal{J}_k^{(t)})$ can be updated incrementally via Theorem~\ref{QR_update}, avoiding a full recomputation.
\begin{theorem}[Incremental QR Update~{\cite{1997_GroteHuckle_ParallelSPAI}}]\label{QR_update}
Suppose that the expanded submatrix at step~$t$ has the block structure
\begin{equation*}
    \hat{A}^{(k,t)} = \begin{bmatrix} \hat{A}^{(k,t-1)} & A(\mathcal{I}_{k}^{(t-1)}, \{j_t\}) \\  & A(\tilde{\mathcal{I}}_{k}^{(t)}, \{j_t\}) \end{bmatrix},
\end{equation*}
where $\hat{A}^{(k,t-1)} = \hat{Q}^{(k,t-1)} R^{(k,t-1)}$ is the reduced QR factorization from step~$t-1$. Then the reduced QR factors $\hat{Q}^{(k,t)}$ and $R^{(k,t)}$ of $\hat{A}^{(k,t)}$ can be updated incrementally as
\begin{equation}\label{qr_update}
    \hat{Q}^{(k,t)} = \begin{bmatrix} \hat{Q}^{(k,t-1)} & q^{(k,t)}_{1} \\  & q^{(k,t)}_{2} \end{bmatrix}, \quad 
    R^{(k,t)} = \begin{bmatrix} R^{(k,t-1)} & z^{(k,t)}_{1} \\  & z^{(k,t)}_{2} \end{bmatrix},
\end{equation}
where \(q^{(k,t)}_{1}\in\mathbb{C}^{|\mathcal{I}_{k}^{(t-1)}|}\), \(q^{(k,t)}_{2}\in\mathbb{C}^{|\tilde{\mathcal{I}}_{k}^{(t)}|}\), \(z^{(k,t)}_{1}\in\mathbb{C}^{|\mathcal{J}_{k}^{(t-1)}|}\), and \(z^{(k,t)}_{2}\in\mathbb{C}\).
\end{theorem}
Although dynamic SPAI implementations often add multiple indices per step for efficiency~\cite{1998_GouldScott_AdaptiveSPAI,1997_GroteHuckle_ParallelSPAI,1998_Huckle_EfficientSPAI}, selecting them based on individual residual reductions ignores column interactions and may introduce redundant fill.
Single-index augmentation avoids this issue and aligns naturally with the incremental updates and sequential formulation developed in subsequent sections.

\subsection{Reinforcement Learning (RL)}\label{sec:rl}

Reinforcement learning (RL) addresses sequential
decision-making problems through interactions
between an agent and its environment~\cite{murphy2024reinforcement,sutton2018reinforcement}.
Such problems are commonly formulated as
Markov decision processes (MDPs), specified
by the tuple
$(\mathcal{S},\mathcal{A},\mathcal{P},
\mathcal{R},\gamma)$,
where $\mathcal{S}$ and $\mathcal{A}$
denote the state and action spaces, respectively.
$\mathcal{P}$ is the state-transition
probability,
$\mathcal{R}$ is the reward function,
and $\gamma\in[0,1]$ is the discount factor.
At timestep $t$, the agent observes
the current state $z_t\in\mathcal{S}$
and selects an action $a_t$ according
to a policy $\pi(\cdot\mid z_t)$.
The environment then transitions to
$z_{t+1}$ according to
$\mathcal{P}(z_{t+1}\mid z_t,a_t)$,
and the agent receives a reward
$r_t=\mathcal{R}(z_t,a_t,z_{t+1})$.

The objective of RL is to find a policy $\pi$ that maximizes
the expected cumulative discounted reward
\begin{equation}\label{eq:rl_objective}
    \max_{\pi}
    \mathbb{E}_{\tau\sim\pi}
    \left[
        \sum_{t=1}^{T}
        \gamma^{t-1}r_t
    \right],
\end{equation}
where $\tau=(z_1,a_1,r_1,\dots,z_T,a_T,r_T,z_{T+1})$ denotes a trajectory
generated under~$\pi$ and $T$
is the terminal timestep.

\subsection{Challenges of RL for SPAI}\label{challenges RL}
Since RL algorithms are well developed, the main difficulty in applying RL to dynamic SPAI lies in formulating a tractable MDP for sparsity-pattern selection.

In principle, constructing the entire preconditioner~$M$ can be treated as a single decision process, where each action adds a nonzero entry to~$M$ and the reward measures the reduction in $\|I - AM\|_{\mathsf F}^2$.
For large sparse matrices, however, this global formulation is intractable: it involves an $\mathcal{O}(n^2)$ action space and requires encoding both~$A$ and~$M$.
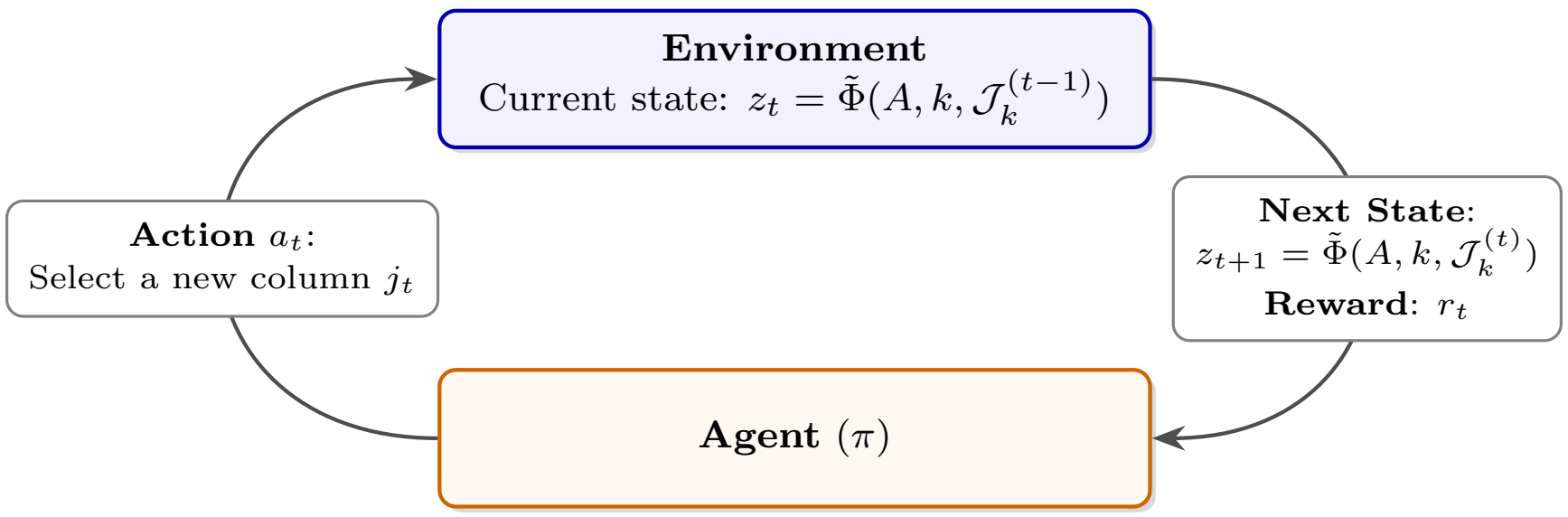
\begin{figure}[t!]
    \centering
    \begin{tikzpicture}[
        node distance = 1.6cm, 
        env box/.style={
            rectangle, draw=blue!70!black, fill=blue!5, thick,
            minimum width=5.2cm, minimum height=1.0cm, % 
            rounded corners=0.8ex, align=center, font=\footnotesize,
            inner xsep=6pt, inner ysep=4pt,
            drop shadow={shadow xshift=1.2pt, shadow yshift=-1.2pt, opacity=0.3}
        },
        agent box/.style={
            rectangle, draw=orange!80!black, fill=orange!5, thick,
            minimum width=5.2cm, minimum height=1.0cm, % 
            rounded corners=0.8ex, align=center, font=\footnotesize,
            inner xsep=6pt, inner ysep=4pt,
            drop shadow={shadow xshift=1.2pt, shadow yshift=-1.2pt, opacity=0.3}
        },
        label box/.style={
            rectangle, draw=black!50, fill=white, semithick,
            rounded corners=0.8ex, align=center, font=\scriptsize,
            inner sep=4.5pt % 
        },
        arrow/.style={
            -{Stealth[scale=1.05]}, thick, draw=black!70
        }
    ]

    \node[env box] (env) {\textbf{Environment} \\ Current state: $z_t = \tilde\Phi(A, k, \mathcal{J}_{k}^{(t-1)})$};
    \node[agent box, below=of env] (agent) {\textbf{Agent} ($\pi$)};

    \draw[arrow] (agent.west) to[out=180, in=180, distance=2.1cm]
        node[label box, midway] {
            \textbf{Action} $a_t$: \\ 
            Select a new column $j_t$
        } (env.west);

    \draw[arrow] (env.east) to[out=0, in=0, distance=2.1cm]
        node[label box, midway] {
            \textbf{Next State}: \\
            $z_{t+1}=\tilde\Phi(A,k,\mathcal{J}_k^{(t)})$ \\[0.6mm]
            \textbf{Reward}: $r_t$
        } (agent.east);
    
    \end{tikzpicture}
    \caption{Schematic of the direct columnwise MDP for the $k$th column at timestep~$t$. Given the state $z_t = \tilde{\Phi}(A, k, \mathcal{J}_k^{(t-1)})$ produced by a state representation function~$\tilde{\Phi}$, the agent selects $j_t \notin \mathcal{J}_k^{(t-1)}$ to form $\mathcal{J}_k^{(t)} = \mathcal{J}_k^{(t-1)} \cup \{j_t\}$ and receives the immediate reward $r_t = \|s_k^{(t-1)}\|_2^2 - \|s_k^{(t)}\|_2^2$.}
    \label{fig:rl_diagram}
\end{figure}

A natural remedy is to exploit the columnwise decomposition~\eqref{eq:subproblems} and regard each subproblem as an independent MDP, as illustrated in Figure~\ref{fig:rl_diagram}.
Although this decomposition lowers the per-step action space from $\mathcal{O}(n^2)$ to $\mathcal{O}(n)$, the resulting space remains prohibitively large: when $n = 10^6$, an agent must choose among nearly a million indices, far exceeding the token-level action spaces of modern large language models.
Moreover, the state still depends explicitly on the full matrix~$A$, incurring substantial representation overhead as~$n$ grows.
To address these challenges, we design a lightweight MDP in Section~\ref{sec: MDP}.

\section[IBEX-SPAI]{Incremental Budget-Adaptive SPAI\newline with Exact Residual-Reduction Evaluation}\label{sec:ibex_spai}

In this section, we present IBEX-SPAI, a learning-free algorithm that addresses the high cost of evaluating the exact residual-reduction criterion and the rigidity of fixed columnwise fill-in limits in classical dynamic SPAI. Beyond constructing high-quality SPAI preconditioners on its own, IBEX-SPAI supports the RL-SPAI framework in Section~\ref{sec:methods} by providing a baseline preconditioner, columnwise nonzero allocations, and a fast computational backbone.

Specifically, Section~\ref{improved_spai} develops an efficient incremental implementation of dynamic SPAI, while Section~\ref{multi-round allocation} introduces an adaptive nonzero allocation strategy under a global sparsity budget and combines both components into the complete IBEX-SPAI algorithm.

\subsection{Efficient Implementation of Dynamic SPAI}\label{improved_spai}

Following the notation for dynamic SPAI in Section~\ref{sec:spai}, we exploit its incremental structure to update the candidate set, residual norm, and exact residual-reduction quantities rather than recomputing them from scratch.

\paragraph{Candidate Set Update}
Rather than reconstructing the candidate set~\eqref{eq: candidates} from the entire shadow $\mathcal{I}_k^{(t-1)}$ at each step~$t \ge 1$, we inspect only the newly introduced shadow rows $\tilde{\mathcal{I}}_k^{(t-1)}$ (with $\tilde{\mathcal{I}}_k^{(0)} = \mathcal{I}_k^{(0)}$ and $\tilde{\mathcal{J}}_k^{(0)} = \emptyset$) to identify the newly discovered candidates,
\begin{equation}\label{new_candidates}
    \hat{\mathcal{J}}_k^{(t)}
    =
    \biggl\{
    j \notin
    \tilde{\mathcal{J}}_k^{(t-1)}
    \cup \mathcal{J}_k^{(t-1)}
    :
    \sum_{i\in\tilde{\mathcal{I}}_k^{(t-1)}}
    |A_{i,j}| \neq 0
    \biggr\},
\end{equation}
and update the candidate set as
\begin{equation}\label{eq:candidate_set_update}
    \tilde{\mathcal{J}}_k^{(t)}
    =
    \bigl(
    \tilde{\mathcal{J}}_k^{(t-1)}
    \setminus \mathcal{J}_k^{(t-1)}
    \bigr)
    \cup \hat{\mathcal{J}}_k^{(t)}.
\end{equation}

\paragraph{Residual Norm Update}
To avoid forming the residual vector or recomputing~\eqref{res_norm1} at each step, we exploit the incremental QR structure~\eqref{qr_update} to update the squared residual norm recursively, as established in the following theorem.
\begin{theorem}[Residual Norm Update]
\label{thm:res_norm_update}
For any step~$t \ge 1$, let
\[
    q^{(k,t)}
    =
    \begin{bmatrix}
        q_1^{(k,t)}\\
        q_2^{(k,t)}
    \end{bmatrix}
\]
be the newly appended column of the reduced orthogonal factor $\hat{Q}^{(k,t)}$ in~\eqref{qr_update}.
Then the restricted optimal residual $\hat{s}_k^{(t)}$ satisfies
\begin{equation}\label{update_residual}
    \hat{s}_k^{(t)}
    =
    \begin{bmatrix}
        \hat{s}_k^{(t-1)}\\
        0
    \end{bmatrix}
    -
    q^{(k,t)}
    (q^{(k,t)})^{\mathsf H}
    \hat{e}_k^{(t)},
\end{equation}
and the squared residual norm satisfies
\begin{equation}\label{eq:residual_norm_update_norm}
    \|s_k^{(t)}\|_2^2
    =
    \|s_k^{(t-1)}\|_2^2
    -
    \left|
    (q^{(k,t)})^{\mathsf H}
    \hat{e}_k^{(t)}
    \right|^2.
\end{equation}
\end{theorem}

\begin{proof}
Since $k \in \mathcal{I}_k^{(0)} \subseteq \mathcal{I}_k^{(t-1)}$ by~\eqref{shadow}, the block structure of $\hat{Q}^{(k,t)}$ in~\eqref{qr_update} implies
\[
    \hat{e}_k^{(t)}
    =
    \begin{bmatrix}
        \hat{e}_k^{(t-1)}\\
        0
    \end{bmatrix},
    \qquad
    (\hat{Q}^{(k,t)})^{\mathsf H}\hat{e}_k^{(t)}
    =
    \begin{bmatrix}
        (\hat{Q}^{(k,t-1)})^{\mathsf H}\hat{e}_k^{(t-1)}\\
        (q^{(k,t)})^{\mathsf H}\hat{e}_k^{(t)}
    \end{bmatrix}.
\]
Substituting these relations into~\eqref{eq:res_vec} immediately yields~\eqref{update_residual}.
Applying~\eqref{res_norm1} with $\|\hat{e}_k^{(t)}\|_2^2 = \|\hat{e}_k^{(t-1)}\|_2^2$ gives
\begin{align*}
    \|s_k^{(t)}\|_2^2
    &= \|\hat{e}_k^{(t)}\|_2^2 - \|(\hat{Q}^{(k,t)})^{\mathsf H}\hat{e}_k^{(t)}\|_2^2 \\
    &= \|\hat{e}_k^{(t-1)}\|_2^2 - \|(\hat{Q}^{(k,t-1)})^{\mathsf H}\hat{e}_k^{(t-1)}\|_2^2 - |(q^{(k,t)})^{\mathsf H}\hat{e}_k^{(t)}|^2 \\
    &= \|s_k^{(t-1)}\|_2^2 - |(q^{(k,t)})^{\mathsf H}\hat{e}_k^{(t)}|^2,
\end{align*}
which completes the proof.
\end{proof}
Because $\hat{e}_k^{(t)}$ has only a single nonzero entry, updating $\|s_k^{(t)}\|_2^2$ via~\eqref{eq:residual_norm_update_norm} requires only $\mathcal{O}(1)$ work once $q^{(k,t)}$ is available.

\paragraph{Exact Residual-Reduction Update}
To avoid the BLAS-3 GEMM operation in directly evaluating~\eqref{eq:exact_reduction}, we update the numerator and denominator recursively, as established in Theorem~\ref{thm:reduction_update}.
\begin{theorem}[Exact Residual-Reduction Update]
\label{thm:reduction_update}
Under the incremental QR structure in Theorem~\ref{QR_update}, for any $t \ge 2$ and any candidate $j \in \tilde{\mathcal{J}}_k^{(t)}$, let
\[
    g_j^{(t-1)}
    =
    (q^{(k,t-1)})^{\mathsf H}
    A(\mathcal{I}_k^{(t-1)},\{j\}).
\]
Then the squared projection norm in the denominator of~\eqref{eq:exact_reduction} satisfies
\begin{equation}\label{eq:denom_update}
    \|(Q^{(k,t-1)})^{\mathsf H}Ae_j\|_2^2
    =
    \|(Q^{(k,t-2)})^{\mathsf H}Ae_j\|_2^2
    +
    |g_j^{(t-1)}|^2,
\end{equation}
and the inner product in the numerator satisfies
\begin{equation}\label{eq:num_update}
    (s_k^{(t-1)})^{\mathsf H}Ae_j
    =
    (s_k^{(t-2)})^{\mathsf H}Ae_j
    -
    (\hat{e}_k^{(t-1)})^{\mathsf H}
    q^{(k,t-1)} g_j^{(t-1)}.
\end{equation}
\end{theorem}

\begin{proof}
Since each zero-padded factor and residual is supported on its corresponding shadow, the incremental block structure in~\eqref{qr_update} gives
\begin{align*}
    (Q^{(k,t-1)})^{\mathsf H}Ae_j
    &= (\hat{Q}^{(k,t-1)})^{\mathsf H}
       A(\mathcal{I}_k^{(t-1)},\{j\}) \\
    &= \begin{bmatrix}
           (\hat{Q}^{(k,t-2)})^{\mathsf H}
           A(\mathcal{I}_k^{(t-2)},\{j\})\\
           g_j^{(t-1)}
       \end{bmatrix}
    = \begin{bmatrix}
          (Q^{(k,t-2)})^{\mathsf H}Ae_j\\
          g_j^{(t-1)}
      \end{bmatrix}.
\end{align*}
Taking the squared Euclidean norm of both sides yields~\eqref{eq:denom_update}.
For~\eqref{eq:num_update}, taking the conjugate transpose of~\eqref{update_residual} at step~$t-1$ and multiplying on the right by $A(\mathcal{I}_k^{(t-1)},\{j\})$ similarly gives
\begin{align*}
    (s_k^{(t-1)})^{\mathsf H}Ae_j
    &= (\hat{s}_k^{(t-1)})^{\mathsf H}
       A(\mathcal{I}_k^{(t-1)},\{j\}) \\
    &= (\hat{s}_k^{(t-2)})^{\mathsf H}
       A(\mathcal{I}_k^{(t-2)},\{j\})
       - (\hat{e}_k^{(t-1)})^{\mathsf H}
         q^{(k,t-1)} g_j^{(t-1)} \\
    &= (s_k^{(t-2)})^{\mathsf H}Ae_j
       - (\hat{e}_k^{(t-1)})^{\mathsf H}
         q^{(k,t-1)} g_j^{(t-1)},
\end{align*}
which completes the proof.
\end{proof}

When starting from an empty sparsity pattern $\mathcal{J}_k^{(0)} = \emptyset$, the first iteration is initialized directly for each $j \in \tilde{\mathcal{J}}_k^{(1)}$ with $s_k^{(0)} = e_k$ and the empty orthogonal factor $Q^{(k,0)}$, giving
\[
    (s_k^{(0)})^{\mathsf H}Ae_j = A_{k,j},
    \qquad
    \|(Q^{(k,0)})^{\mathsf H}Ae_j\|_2^2 = 0.
\]
At step~$t \ge 2$, for inherited candidates $j \in \tilde{\mathcal{J}}_k^{(t-1)} \setminus \mathcal{J}_k^{(t-1)}$, the historical quantities in~\eqref{eq:denom_update}--\eqref{eq:num_update} are already cached from the preceding step.
For newly discovered candidates $j \in \hat{\mathcal{J}}_k^{(t)}$, both historical quantities vanish because $A_{i,j} = 0$ for all $i \in \mathcal{I}_k^{(t-2)}$.
The quantities $g_j^{(t-1)}$ for all $j \in \tilde{\mathcal{J}}_k^{(t)}$ are computed collectively via a single BLAS-2 matrix--vector product,
\[
    (q^{(k,t-1)})^{\mathsf H}
    A(\mathcal{I}_k^{(t-1)},
    \tilde{\mathcal{J}}_k^{(t)}).
\]
With the column norms of $A$ precomputed, evaluating the exact residual-reduction criterion requires only this BLAS-2 operation and scalar updates per candidate, rather than a BLAS-3 GEMM.
Its dominant candidate-evaluation cost therefore matches that of the approximate criterion~\eqref{eq:approx_reduction}, at the modest memory cost of storing one complex and one real scalar per candidate.

\subsection{Adaptive Nonzero Allocation and the IBEX-SPAI Algorithm}\label{multi-round allocation}
Instead of prescribing fixed columnwise fill-in limits $N_k$, we determine them adaptively under a global nonzero budget~$N$ and a columnwise maximum limit~$N_{\max}$.
Denoting by $\mathcal{J}_k$ and $s_k$ the current sparsity pattern and optimal residual of column~$k$, we maintain
\[
    \sum_{k=1}^{n}|\mathcal{J}_k| \le N,
    \qquad
    |\mathcal{J}_k| \le N_k \le N_{\max}.
\]
Without prior knowledge of column difficulty, we initialize the fill-in limits uniformly as
\begin{equation}\label{eq:allo_uniform}
    N_k =
    \min\left(
    \left\lfloor\frac{N}{n}\right\rfloor,
    N_{\max}
    \right),
    \qquad 1\le k\le n.
\end{equation}
After each round of dynamic SPAI augmentation, we redistribute the remaining budget~\(L = N - \sum_{k=1}^{n}|\mathcal{J}_k|\)
among the eligible unconverged columns
\[
    \mathcal{U}
    =
    \bigl\{
    k :
    \|s_k\|_2 > \epsilon,\;
    |\mathcal{J}_k| < N_{\max}
    \bigr\}.
\]
If $L > 0$ and $\mathcal{U} \neq \emptyset$, we assign each $k \in \mathcal{U}$ a positive residual-based weight $w_k$ and update
\begin{equation}\label{algo:Nk}
    N_k =
    \min\left(
    |\mathcal{J}_k|
    +
    \left\lfloor
    \frac{w_k}{
    \sum_{k'\in\mathcal{U}}w_{k'}}\cdot L
    \right\rfloor,
    N_{\max}
    \right),
\end{equation}
which preserves $\sum_{k=1}^{n}|\mathcal{J}_k| \le N$ because the floor terms sum to at most~$L$.
Typical choices include $w_k = \|s_k\|_2 - \epsilon$, $\|s_k\|_2^2 - \epsilon^2$, or $\|s_k\|_2$, assigning different priorities to larger residuals.
Augmentation and reallocation repeat until $L = 0$, $\mathcal{U} = \emptyset$, or no column in $\mathcal{U}$ receives an additional nonzero.

Combining the incremental updates in Section~\ref{improved_spai} with this adaptive allocation strategy yields the complete IBEX-SPAI procedure, summarized in Algorithm~\ref{alg:improved_dynamic_spai}.

\begin{algorithm}[t!]
    \caption{IBEX-SPAI Preconditioner Construction}
    \label{alg:improved_dynamic_spai}
    \begin{algorithmic}[1]

    \Require Sparse nonsingular matrix~$A\in\mathbb{C}^{n\times n}$, global nonzero budget~$N$, columnwise fill-in limit~$N_{\max}$, and residual tolerance~$\epsilon$.

    \Ensure SPAI preconditioner~$M\in\mathbb{C}^{n\times n}$.

    \State Precompute $\|Ae_j\|_2^2$ for $j=1,\dots,n$, set $\mathcal{U}\leftarrow\{1,\dots,n\}$, and allocate $N_k$ for $k=1,\dots,n$ by~\eqref{eq:allo_uniform}.

    \For{$k=1$ to $n$ in parallel}
        \State Initialize
        $\mathcal{J}_k^{(0)}
        =\tilde{\mathcal{J}}_k^{(0)}
        =\emptyset$,
        $\mathcal{I}_k^{(0)}
        =\tilde{\mathcal{I}}_k^{(0)}
        =\{k\}$.
        \label{step: init_start}

        \State Set $\|s_k^{(0)}\|_2^2=1$ and the column-local iteration index $t\leftarrow 1$.
        \label{step: init_end}
    \EndFor

    \Loop

        \For{$k\in\mathcal{U}$ in parallel}

            \While{$|\mathcal{J}_k^{(t-1)}|<N_k$ \textbf{and} $\|s_k^{(t-1)}\|_2>\epsilon$}
                \State Determine newly discovered candidates $\hat{\mathcal{J}}_k^{(t)}$ by~\eqref{new_candidates}.\label{step:candidates_start}

                \State Update the candidate set $\tilde{\mathcal{J}}_k^{(t)}$ by~\eqref{eq:candidate_set_update}.\label{step:candidates_update_end}

                \If{$t=1$}\label{step:exact_reduction_start}
                    \State Initialize cached quantities with $A_{k,j}$ and $0$ for all $j\in\tilde{\mathcal{J}}_k^{(1)}$.
                \Else
                    \State Update cached quantities by~\eqref{eq:denom_update} and~\eqref{eq:num_update}.
                \EndIf\label{step:candidates_end}

                \State Select $j_t\in\tilde{\mathcal{J}}_k^{(t)}$ maximizing the exact residual reduction~\eqref{eq:exact_reduction}.

                \State Update the sparsity pattern $\mathcal{J}_k^{(t)}\leftarrow \mathcal{J}_k^{(t-1)}\cup\{j_t\}$.\label{step:update_start}

                \State Determine $\tilde{\mathcal{I}}_k^{(t)}=\{i\notin\mathcal{I}_k^{(t-1)} : A_{i,j_t}\neq 0\}$ and update $\mathcal{I}_k^{(t)}$.

                \State Incrementally update $\hat{Q}^{(k,t)}$ and $R^{(k,t)}$ by~\eqref{qr_update}.

                \State Update $\|s_k^{(t)}\|_2^2$ by~\eqref{eq:residual_norm_update_norm}.\label{step:update_end}

                \State $t\leftarrow t+1$.
            \EndWhile

        \EndFor

        \State Compute $L\leftarrow N-\sum_{k=1}^{n}|\mathcal{J}_k|$ and update $\mathcal{U}\leftarrow\{k : \|s_k\|_2>\epsilon,\; |\mathcal{J}_k|<N_{\max}\}$.

        \If{$L=0$ \textbf{or} $\mathcal{U}=\emptyset$}
            \State \textbf{break}
        \EndIf

        \State Reallocate $N_k$ for $k\in\mathcal{U}$ by~\eqref{algo:Nk}.

        \If{$N_k=|\mathcal{J}_k|$ for all $k\in\mathcal{U}$}
            \State \textbf{break}
        \EndIf

    \EndLoop

    \For{$k=1$ to $n$ in parallel}
        \State Solve for $\hat{m}_k$ using the final QR factors as in~\eqref{eq: solve m}.\label{step: solve_m_start}

        \State Construct $m_k$ by embedding $\hat{m}_k$ into the positions $\mathcal{J}_k$.\label{step: solve_m_end}
    \EndFor

    \State Assemble $M=[m_1, m_2,\dotsc, m_n]$.

    \State \Return $M$

    \end{algorithmic}
\end{algorithm}

\section[RL-SPAI]{Algebraically Guided Reinforcement Learning for SPAI}\label{sec:methods}

In this section, we present RL-SPAI, a two-stage reinforcement learning framework that refines the sparsity patterns constructed by IBEX-SPAI under the same columnwise nonzero budgets (Figure~\ref{fig:rl_spai_flowchart}).
Specifically, Section~\ref{sec: MDP} formulates a lightweight MDP to address the scalability challenges in Section~\ref{challenges RL}, and Section~\ref{RL_spai} details the complete two-stage RL-SPAI algorithm.

\subsection{Practical and Lightweight MDP Formulation}\label{sec: MDP}

To overcome the scalability bottlenecks of the direct columnwise formulation in Section~\ref{challenges RL}, we design a lightweight MDP that restricts the action space, simplifies the state representation, and aligns the reward with the SPAI objective.

\paragraph{Action Space Reduction}
To keep exploration and policy optimization tractable, we reduce the action space based on the exact residual-reduction criterion~\eqref{eq:exact_reduction}, which can be evaluated efficiently at each step via Section~\ref{improved_spai}.
Specifically, at timestep~$t$, we rank the candidates $j \in \tilde{\mathcal{J}}_k^{(t)}$ in descending order of their residual reductions and retain the top-$l_k$ entries in an ordered \textit{elite set}~$E_k^{(t)}$, where
\[
    |E_k^{(t)}|
    =
    \min\left(
        l_k,
        |\tilde{\mathcal{J}}_k^{(t)}|
    \right)
    \le l_k \ll n.
\]
The agent then selects an action $a_t \in \{1, \dots, |E_k^{(t)}|\}$ and augments $\mathcal{J}_k^{(t-1)}$ with the $a_t$th candidate.
Restricting the agent's choices to~$E_k^{(t)}$ limits the action-space size while providing an algebraic safeguard for action quality.

\paragraph{State Representation}
Rather than encoding the full matrix~$A$ and column index~$k$ as in Figure~\ref{fig:rl_diagram}, we construct the state at timestep~$t$ solely from the current sparsity pattern,
\[
    h_t = \Phi(\mathcal{J}_k^{(t-1)}),
\]
where $\Phi$ denotes a lightweight representation function.
Because each agent is trained specifically for a fixed columnwise subproblem, the relevant algebraic structure of~$A$ and the column context can be captured implicitly through state transitions and reward feedback during learning.

\paragraph{Reward Design}
Starting each episode from an empty sparsity pattern $\mathcal{J}_k^{(0)} = \emptyset$ yields $\|s_k^{(0)}\|_2^2 = 1$.
Following Figure~\ref{fig:rl_diagram}, we define the immediate reward as the single-step squared-residual reduction,
\begin{equation}\label{eq:mdp_reward}
    r_t = \|s_k^{(t-1)}\|_2^2 - \|s_k^{(t)}\|_2^2.
\end{equation}
With an undiscounted setting $\gamma = 1$ and terminal timestep~$T_k$, the learning objective~\eqref{eq:rl_objective} telescopes to
\begin{equation*}
    \mathbb{E}_{\tau\sim\pi}
    \biggl[\sum_{t=1}^{T_k} r_t\biggr]
    =
    \mathbb{E}_{\tau\sim\pi}
    \bigl[
        \|s_k^{(0)}\|_2^2
        -
        \|s_k^{(T_k)}\|_2^2
    \bigr]
    =
    1 -
    \mathbb{E}_{\tau\sim\pi}
    \bigl[\|s_k^{(T_k)}\|_2^2\bigr].
\end{equation*}
Maximizing the expected cumulative reward is therefore equivalent to minimizing the expected final squared residual norm, directly matching the columnwise SPAI objective~\eqref{eq:subproblems}.

Finally, this MDP formulation is algorithm-agnostic, allowing any discrete-action RL algorithm to be employed.

\subsection{Two-Stage RL-SPAI Algorithm}\label{RL_spai}
We now detail the complete two-stage RL-SPAI procedure, summarized in Algorithm~\ref{alg:rl_spai}.
In Stage~I, we execute Algorithm~\ref{alg:improved_dynamic_spai} with tolerance~$\epsilon_0$ to obtain a baseline preconditioner~$M^{(0)}$, columnwise nonzero counts $|\mathcal{J}_k|$, and residual norms $\|s_k\|_2$.
In Stage~II, we train an independent policy $\pi_{\theta^{(k)}}$ in parallel for each column~$k$ with $\|s_k\|_2 > \epsilon$, where $\epsilon$ is a prescribed target tolerance and $|\mathcal{J}_k|$ serves as the maximum episode length.
Throughout training, we track the best residual norm~$R_k$ initialized to~$\|s_k\|_2$, ensuring that Stage~II never degrades~$M^{(0)}$ and allowing training for column~$k$ to stop early once $R_k \le \epsilon$.
To reflect improvement over the baseline without altering the optimal policy, we shift the first-step reward in~\eqref{eq:mdp_reward} to
\begin{equation}\label{eq:reward}
    r_t =
    \begin{cases}
        \|s_k\|_2^2 - \|s_k^{(1)}\|_2^2, & t = 1, \\
        \|s_k^{(t-1)}\|_2^2 - \|s_k^{(t)}\|_2^2, & t > 1,
    \end{cases}
\end{equation}
so that the episode return equals $\|s_k\|_2^2 - \|s_k^{(T_k)}\|_2^2$.

\begin{algorithm}[t!]
    \caption{RL-SPAI Preconditioner Construction}
    \label{alg:rl_spai}
    \begin{algorithmic}[1]
        \algrenewcommand{\algorithmiccomment}[1]{%
        \unskip\nobreak\hfill\penalty50\hskip1em\hbox{}\nobreak\hfill
  \mbox{\footnotesize$\triangleright$\,#1}%
}

    \Require Sparse nonsingular matrix~$A\in\mathbb{C}^{n\times n}$,
    global nonzero budget~$N$,
    columnwise fill-in limit~$N_{\max}$,
    residual tolerances~$\epsilon_0$ and~$\epsilon$,
    numbers of training episodes~$\{C_k\}_{k=1}^n$,
    and elite set sizes~$\{l_k\}_{k=1}^n$.
    \Ensure SPAI preconditioner~$M\in\mathbb{C}^{n\times n}$.

    \State Execute Algorithm~\ref{alg:improved_dynamic_spai}
    with tolerance~$\epsilon_0$ to obtain
    $M^{(0)}$, $\{|\mathcal{J}_k|\}_{k=1}^n$,
    and $\{\|s_k\|_2\}_{k=1}^n$.
    \State Set $m_k \leftarrow M^{(0)}e_k$ for $k=1,\dots,n$.
    \For{each $k\in\{1,\dots,n\}$ with $\|s_k\|_2>\epsilon$ in parallel}
        \State Initialize $\theta^{(k)}$ and $R_k\leftarrow\|s_k\|_2$.

        \For{episode $c=1$ to $C_k$}

            \State Initialize
            $\mathcal{J}_k^{(0)}$,
            $\tilde{\mathcal{J}}_k^{(0)}$,
            $\mathcal{I}_k^{(0)}$,
            $\tilde{\mathcal{I}}_k^{(0)}$,
            $\|s_k^{(0)}\|_2^2$,
            and $t\leftarrow 1$.
            \Comment{Alg.~\ref{alg:improved_dynamic_spai}, lines~\ref{step: init_start}--\ref{step: init_end}}

            \State Set $h_1\leftarrow\Phi(\mathcal{J}_k^{(0)})$.

            \While{$|\mathcal{J}_k^{(t-1)}|<|\mathcal{J}_k|$ \textbf{and} $\|s_k^{(t-1)}\|_2>\epsilon$}

                \State Update the candidate set $\tilde{\mathcal{J}}_k^{(t)}$.
    \Comment{Alg.~\ref{alg:improved_dynamic_spai}, lines~\ref{step:candidates_start}--\ref{step:candidates_update_end}}

                \State Initialize or update cached quantities. \Comment{Alg.~\ref{alg:improved_dynamic_spai}, lines~\ref{step:exact_reduction_start}--\ref{step:candidates_end}}

                \State Rank $\tilde{\mathcal{J}}_k^{(t)}$ by~\eqref{eq:exact_reduction} and retain the top-$l_k$ candidates in $E_k^{(t)}$.

                \State Sample $a_t\sim \pi_{\theta^{(k)}}(\cdot\mid h_t)$ and select $j_t$ as the $a_t$th candidate in $E_k^{(t)}$.

                \State Update $\mathcal{J}_k^{(t)}$, the QR factors, and $\|s_k^{(t)}\|_2^2$. \Comment{
                    Alg.~\ref{alg:improved_dynamic_spai}, lines~\ref{step:update_start}--\ref{step:update_end}
                }

                \State Compute $h_{t+1}\leftarrow\Phi(\mathcal{J}_k^{(t)})$ and $r_t$ by~\eqref{eq:reward}.

                \State Collect the transition $(h_t,a_t,r_t,h_{t+1})$ for policy optimization.

                \State $t\leftarrow t+1$.

            \EndWhile

          \If{$\|s_k^{(t-1)}\|_2<R_k$}
              \State Update $R_k\leftarrow\|s_k^{(t-1)}\|_2$ and solve for $m_k$. \Comment{Alg.~\ref{alg:improved_dynamic_spai}, lines~\ref{step: solve_m_start}--\ref{step: solve_m_end}}

          \EndIf

          \If{$R_k\le\epsilon$}
              \State \textbf{break}
          \EndIf

          \State Update $\theta^{(k)}$ using the collected transitions.

      \EndFor

    \EndFor

    \State Assemble $M=[m_1, m_2,\dotsc, m_n]$.
    \State \Return $M$

    \end{algorithmic}
\end{algorithm}

\section{Numerical Experiments}\label{sec: experiments}

In this section, we evaluate IBEX-SPAI and RL-SPAI on $888$ sparse linear systems with orders up to $10^7$.
Specifically, Section~\ref{sec:exp_setup} describes the experimental settings, Section~\ref{sec:effectiveness} benchmarks both methods against classical algebraic and graph neural preconditioners, Section~\ref{sec:ibex_ablation} presents an ablation study of IBEX-SPAI, Section~\ref{sec:rl_analysis} analyzes the key mechanisms of RL-SPAI, and Section~\ref{sec:shifted_systems} examines the generalization of RL-SPAI sparsity patterns to shifted linear systems.

\subsection{Experimental Settings}\label{sec:exp_setup}

\paragraph{Benchmarks}
All test matrices are square, real-valued, and nonsingular, drawn from the SuiteSparse Matrix Collection~\cite{davis2011suitesparse}.
We exclude symmetric positive definite (SPD) matrices, since our preconditioners are designed for general sparse matrices and SPD systems are served by dedicated preconditioners~\cite{meijerink1977iterative,lin1999incomplete,benzi1996ainv}.
The test matrices are partitioned into two sets.
\emph{Benchmark~I} retains all $781$ nonsingular matrices from the benchmark suite of GNP~\cite{2025_Chen_GNP} and GMP~\cite{2026_Zhang_GNNMultilevelPrecond} (orders $10^3$--$10^5$ with fewer than $2 \times 10^6$ nonzeros) for direct comparison with graph neural preconditioners.
To assess scalability, \emph{Benchmark~II} comprises $107$ large-scale SuiteSparse matrices with orders ranging from $10^5$ to $10^7$.

\paragraph{Solvers and stopping criterion}
We evaluate all preconditioners with right-preconditioned BiCGSTAB~\cite{vandervorst1992bicgstab}, GMRES(100), and unrestarted GMRES~\cite{saad1986gmres} (using FGMRES~\cite{saad1993fgmres} for the nonlinear GNP and GMP).
All Krylov solvers are adapted from \texttt{cupyx.scipy.sparse.linalg} and executed on the GPU in double precision.
Each system uses $b = A\mathbf{1}$ and initial guess $x_0 = \mathbf{0}$.
Convergence is declared when the normwise backward error~\cite{higham2002accuracy,rigal1967compatibility} satisfies
\begin{equation}\label{eq:normwise_bw_error}
    \eta_i \coloneqq \eta(x_i) = \frac{\|b - Ax_i\|_2}{\|A\|_2 \|x_i\|_2 + \|b\|_2} \le \eta_{\mathrm{tol}} = 10^{-12},
\end{equation}
where $\|A\|_2$ is estimated via \texttt{torch.svd\_lowrank}.
A solve is marked unconverged if~\eqref{eq:normwise_bw_error} is not met within $5000$ BiCGSTAB iterations or $1000$ GMRES/FGMRES iterations.

\paragraph{Compute environment}
All experiments are conducted on a Linux cluster node equipped with an NVIDIA A100-SXM4-80GB GPU, Intel Xeon Platinum 8369B CPUs ($2.90\,\mathrm{GHz}$), and $128\,\mathrm{GB}$ of host memory.
The code is implemented in CUDA~C and Python and executed on the GPU whenever supported.
Specifically, CUDA~C implements SPAI construction and RL rollout sampling, whereas PyTorch handles policy training and parameter updates.

\paragraph{Configurations}
For all SPAI-type preconditioners, we first apply column normalization $\hat{A} = A D^{-1}$ with a diagonal matrix $D$ so that every column of $\hat{A}$ has unit $2$-norm.
We then construct an approximate inverse $\hat{M}$ for $\hat{A}$ and apply the right preconditioner as $v \mapsto D^{-1}(\hat{M}v)$ without explicitly rescaling $\hat{M}$.
In Stage~I, we perform at most four rounds of adaptive reallocation~\eqref{algo:Nk} with
\[
    N_{\max} = 256, \qquad
    N = \min\bigl(5\cdot\nnz(A),\, n N_{\max}\bigr), \qquad
    \epsilon_0 = 0.2, \qquad
    w_k = \|s_k\|_2^2 - \epsilon_0^2.
\]
In Stage~II, the observation vector $h_t = \Phi(\mathcal{J}_k^{(t-1)}) \in \mathbb{R}^{|\mathcal{J}_k|}$ encodes the indices $j_1, \dotsc, j_{t-1}$ selected prior to step~$t$ as
\[
    (h_t)_r =
    \begin{cases}
        (j_r - 1)/n, & 1 \le r \le t - 1, \\
        -1, & t \le r \le |\mathcal{J}_k|.
    \end{cases}
\]
We fix the elite set size to $l_k = 16$ and optimize each column's policy using Proximal Policy Optimization (PPO)~\cite{schulman2017ppo} adapted from Stable-Baselines3~\cite{raffin2021stable}, with separate three-layer MLP actor and critic networks (two $\tanh$ hidden layers and a linear output layer).

\paragraph{Compared methods}
We compare IBEX-SPAI and RL-SPAI against two recent graph neural preconditioners, GNP~\cite{2025_Chen_GNP} and GMP~\cite{2026_Zhang_GNNMultilevelPrecond}, and four classical algebraic preconditioners: Jacobi, zero-fill incomplete LU (ILU(0)), incomplete LU with threshold and partial pivoting (ILUTP)~\cite{li2011supernodal,saad1994ilut}, and the dynamic SPAI method of Grote and Huckle~\cite{1997_GroteHuckle_ParallelSPAI} (GH-SPAI).
GNP and GMP are taken from their official repositories with default preprocessing and hyperparameters.\footnote{GNP: \url{https://github.com/jiechenjiechen/GNP} and GMP: \url{https://github.com/zzechenzhang/GMP}.}
ILU(0) is factorized via NVIDIA cuSPARSE (\texttt{csrilu02}, accessed through CuPy), whereas ILUTP is factorized on the CPU via SuperLU~\cite{li2005superlu,li2011supernodal} (accessed through SciPy) with \texttt{fill\_factor=5}.
Both apply their sparse triangular solves on the GPU via cuSPARSE SpSM.
GH-SPAI is adapted from our IBEX-SPAI implementation by replacing the exact criterion~\eqref{eq:exact_reduction} with the approximate criterion~\eqref{eq:approx_reduction} and removing the auxiliary arrays and updates specific to exact evaluation.

\paragraph{Evaluation metric}
To compare converged solves across a test set $\mathcal{T}$ and a method set $\mathcal{M}$, we use Dolan--Mor\'e performance profiles~\cite{dolan2002benchmarking}.
For each problem $p \in \mathcal{T}$ and preconditioner $s \in \mathcal{M}$, the performance ratio $r_{p,s}$ is the ratio of its solve time to the shortest solve time among all methods in $\mathcal{M}$ that solve $p$.
We set $r_{p,s} = +\infty$ if preconditioner construction fails, the solver breaks down, or~\eqref{eq:normwise_bw_error} is not met within the iteration limit.
For any $\tau \ge 1$, the performance profile is defined as
\begin{equation*}
    \rho_s(\tau) = \frac{1}{|\mathcal{T}|}\,\Bigl|\bigl\{p \in \mathcal{T} : r_{p,s} \le \tau\bigr\}\Bigr|,
\end{equation*}
which gives the fraction of problems solved within a factor $\tau$ of the fastest method.
In particular, $\rho_s(1)$ is the proportion of fastest solves, and $\lim_{\tau \to \infty} \rho_s(\tau)$ is the overall solve success rate.

\subsection{Comprehensive Evaluation}\label{sec:effectiveness}
A practical preconditioner should balance effective convergence acceleration, low application overhead, and acceptable construction cost.
In this subsection, our evaluation focuses on these three aspects.

During preconditioner construction, ILU(0) and ILUTP fail on $61.6\%$ and $43.6\%$ of the $888$ test matrices, respectively, mainly due to factorization breakdown caused by zero or small pivots.
On Benchmark~II ($n > 10^5$), GNP and GMP fail on $10.3\%$ and $34.6\%$ of the matrices, respectively, as retaining multilayer intermediate activation tensors for backpropagation during training leads to out-of-memory (OOM) errors.

\subsubsection{Effectiveness}
\begin{figure}[t!]
    \centering
    \includegraphics[width=0.9\linewidth]{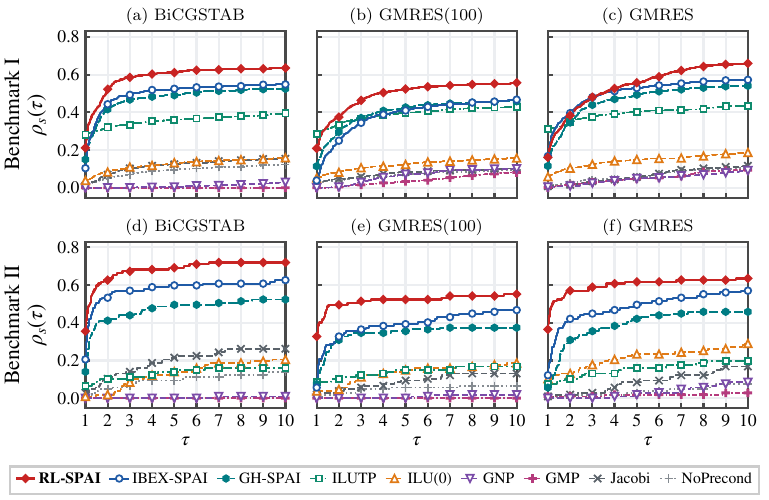}
    \caption{Dolan--Mor\'e performance profiles of GPU iterative solve time (excluding preconditioner setup). Higher curves indicate better performance.}
    \label{fig:solve_time_profiles}
\end{figure}

In terms of success rates (Table~\ref{tab:solve_success}) and solving performance (Figure~\ref{fig:solve_time_profiles}), the SPAI-type methods substantially outperform the other classical algebraic and GNN-based preconditioners across all three Krylov solvers on both benchmarks.
Among them, IBEX-SPAI outperforms GH-SPAI, while RL-SPAI further increases the overall success rate by $7.1$--$8.3$ percentage points and achieves the best performance.
Moreover, the advantages of our methods are even more pronounced on large-scale problems (Benchmark~II).
\begin{table}[t!]
    \centering
    \caption{Success rates (\%) of the preconditioned Krylov solvers on Benchmark~I (B-I), Benchmark~II (B-II), and all $888$ matrices (All), with construction failures counted as unconverged solves. Best results are in bold.}
    \label{tab:solve_success}
    \small
    \renewcommand{\arraystretch}{1.18}
    \setlength{\tabcolsep}{4.8pt}
    \setlength{\aboverulesep}{3pt}
    \setlength{\belowrulesep}{3pt}
        \begin{tabular}{@{}l c rrr c rrr c rrr@{}}
        \toprule
        \multirow{2}{*}{\textbf{Method}} & & \multicolumn{3}{c}{\textbf{BiCGSTAB}} & & \multicolumn{3}{c}{\textbf{GMRES(100)}} & & \multicolumn{3}{c}{\textbf{GMRES}} \\
        \cmidrule(lr){3-5}\cmidrule(lr){7-9}\cmidrule(l){11-13}
        & & \textbf{B-I} & \textbf{B-II} & \textbf{All} & & \textbf{B-I} & \textbf{B-II} & \textbf{All} & & \textbf{B-I} & \textbf{B-II} & \textbf{All} \\
        \midrule
        NoPrecond & & 19.1 & 22.4 & 19.5 & & 13.6 & 15.9 & 13.9 & & 39.7 & 20.6 & 37.4 \\
        Jacobi & & 26.6 & 29.9 & 27.0 & & 20.0 & 22.4 & 20.3 & & 33.4 & 33.6 & 33.4 \\
        ILU(0) & & 25.7 & 48.6 & 28.5 & & 21.5 & 32.7 & 22.9 & & 26.2 & 50.5 & 29.2 \\
        ILUTP & & 47.0 & 28.0 & 44.7 & & 47.1 & 22.4 & 44.1 & & 47.1 & 26.2 & 44.6 \\
        GNP & & 5.9 & 3.7 & 5.6 & & 16.4 & 13.1 & 16.0 & & 34.6 & 23.4 & 33.2 \\
        GMP & & 4.9 & 0.9 & 4.4 & & 16.3 & 10.3 & 15.5 & & 34.2 & 15.9 & 32.0 \\
        GH-SPAI & & 56.0 & 53.3 & 55.6 & & 51.7 & 44.9 & 50.9 & & 61.7 & 54.2 & 60.8 \\
        % \addlinespace[3pt]
        \midrule
        IBEX-SPAI & & 57.9 & 67.3 & 59.0 & & 53.0 & 48.6 & 52.5 & & 62.7 & 64.5 & 63.0 \\
        RL-SPAI & & \textbf{66.1} & \textbf{72.0} & \textbf{66.8} & & \textbf{59.9} & \textbf{57.0} & \textbf{59.6} & & \textbf{72.0} & \textbf{66.4} & \textbf{71.3} \\
        \bottomrule
        \end{tabular}
\end{table}

\subsubsection{Application and Construction Cost}
As shown in Table~\ref{tab:setup_apply_storage_888_BI_BII}, the SPAI-type methods are one to two orders of magnitude faster to apply than the ILU-type and GNN-based preconditioners.
For setup time, IBEX-SPAI is comparable to GH-SPAI on Benchmark~I and substantially faster than both GH-SPAI and ILUTP on Benchmark~II.
Despite its additional training overhead, RL-SPAI remains competitive with the GNN-based methods and faster than GMP on both benchmarks.
\begin{table}[t!]
    \centering
    \caption{Median single-application GPU latency ($v \mapsto M(v)$) and setup time over successful constructions.}
    \label{tab:setup_apply_storage_888_BI_BII}
    \small
    \renewcommand{\arraystretch}{1.16}
    \setlength{\tabcolsep}{5pt}
    \newcommand{\costHead}[1]{\makebox[37pt][r]{\textbf{#1}}}
    \begin{tabular*}{0.72\linewidth}{@{\extracolsep{\fill}}l c rr c rr@{}}
        \toprule
        \multirow{2}{*}{\textbf{Method}} & & \multicolumn{2}{c}{\textbf{Apply (ms)}} & & \multicolumn{2}{c@{}}{\textbf{Setup (s)}} \\
        \cmidrule(lr){3-4}\cmidrule(l){6-7}
        & & \costHead{B-I} & \costHead{B-II} & & \costHead{B-I} & \costHead{B-II} \\
        \midrule
        Jacobi & & 0.014 & 0.014 & & --- & --- \\
        ILU(0) & & 0.796 & 6.955 & & 0.59 & 1.13 \\
        ILUTP & & 2.317 & 45.921 & & 0.06 & 17.87 \\
        GNP & & 5.019 & 26.175 & & 28.03 & 346.99 \\
        GMP & & 14.575 & 35.224 & & 81.42 & 888.74 \\
        GH-SPAI & & 0.068 & 0.096 & & 1.03 & 11.08 \\
        \midrule
        IBEX-SPAI & & 0.067 & 0.104 & & 1.12 & 5.86 \\
        RL-SPAI & & 0.067 & 0.103 & & 44.84 & 774.75 \\
        \bottomrule
    \end{tabular*}\par

    \vspace{5pt}
    \begin{minipage}{0.72\linewidth}
        \footnotesize\raggedright
        B-I and B-II denote Benchmarks~I and~II, respectively. Only successful constructions are included.
    \end{minipage}
\end{table}

\subsection{Ablation Study of IBEX-SPAI}\label{sec:ibex_ablation}
In this subsection, we further examine the role of the exact residual-reduction criterion in preconditioner construction and design an additional ablation experiment to evaluate the speedup of the incremental update scheme in Section~\ref{improved_spai}.

\subsubsection{Exact versus Approximate Residual-Reduction Criterion}
\begin{figure}[t!]
    \centering
    \includegraphics[width=0.9\linewidth]{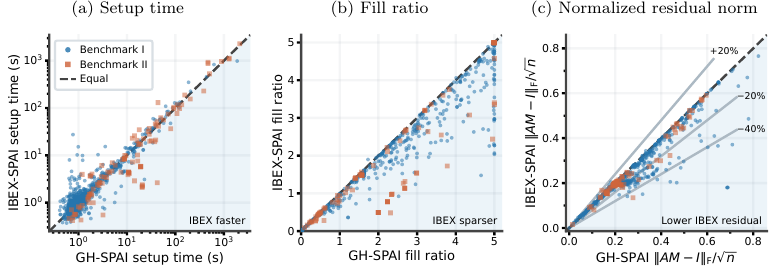}
    \caption{Matrix-by-matrix comparison of GH-SPAI and IBEX-SPAI across all $888$ test matrices in~(a) setup time, (b)~fill ratio $\nnz(M)/\nnz(A)$, and~(c) normalized Frobenius residual $\|I - AM\|_{\mathsf{F}}/\sqrt{n}$. Points below the dashed diagonal favor IBEX-SPAI, and the solid lines in~(c) mark percentage changes relative to GH-SPAI.}
    \label{fig:ibex_gh_setup_fill_residual}
\end{figure}

Figure~\ref{fig:ibex_gh_setup_fill_residual} shows that IBEX-SPAI achieves a lower fill ratio than GH-SPAI on $68\%$ of the matrices and a smaller normalized Frobenius residual on $72\%$, with comparable overall setup time.
This is because the exact criterion~\eqref{eq:exact_reduction} avoids the bias of~\eqref{eq:approx_reduction} and enables more effective entry selection.
Consequently, columns often converge in fewer steps, offsetting the extra per-step update cost.

\subsubsection{Incremental Update versus Direct Recomputation}
\begin{figure}[t!]
    \centering
    \includegraphics[width=0.7\linewidth]{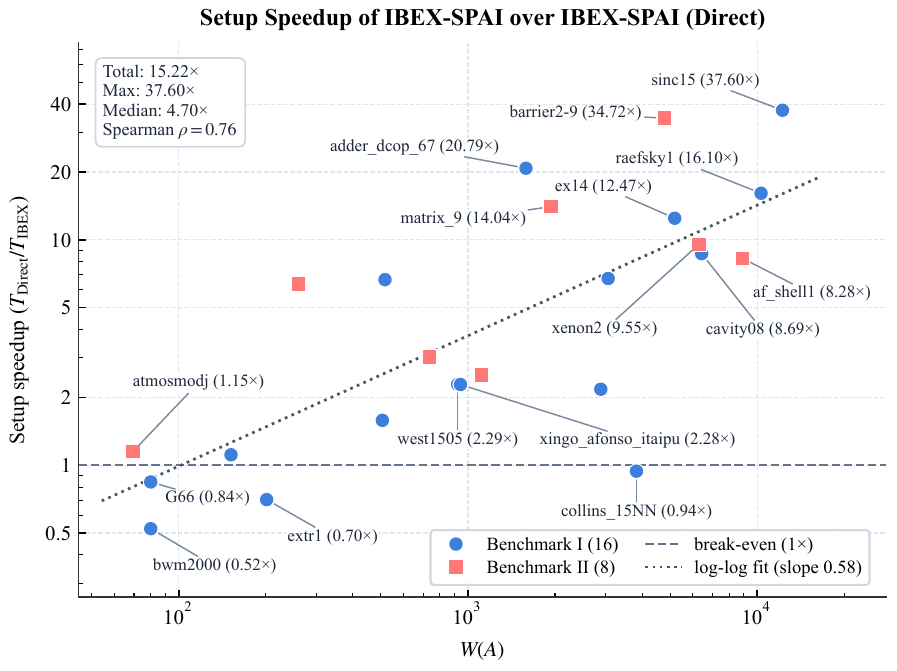}
    \caption{Setup speedup of IBEX-SPAI over IBEX-SPAI~(Direct) versus the projection workload $W(A) = t_{\max}\,\nnz(A)/n$ on a stratified random sample of $24$ matrices, where $t_{\max}$ is the maximum column fill-in and $\nnz(A)/n$ is the average column degree.}
    \label{fig:exp_ablation_block2}
\end{figure}

We compare IBEX-SPAI with a nonincremental variant, IBEX-SPAI~(Direct), that directly recomputes~\eqref{eq:exact_reduction} at each step.
This evaluation uses a stratified random sample of $16$ matrices from Benchmark~I and $8$ from Benchmark~II.
Across all $24$ matrices, both variants produce identical sparsity patterns, with a maximum absolute difference of $1.74 \times 10^{-6}$ in $\|I - AM\|_{\mathsf{F}}$.
In terms of runtime (Figure~\ref{fig:exp_ablation_block2}), incremental updating achieves an aggregate speedup of $15.22\times$, and the speedup increases substantially with the projection workload~$W$.
For the only four matrices with speedups below $1\times$, setup completes within $0.16\,\mathrm{s}$.

\subsection{Mechanism Analysis of Two-Stage RL-SPAI}\label{sec:rl_analysis}
In this subsection, we examine two key mechanisms of RL-SPAI: how adaptive nonzero allocation enhances subsequent RL refinement, and how Stage~II policies evolve during training.
As a representative case study, we consider \texttt{Schenk\_IBMNA/c-26} ($n = 4{,}307$, $\nnz(A) = 34{,}537$) from Benchmark~I, where $3{,}152$ columns are trained in Stage~II.

\subsubsection{Effect of Adaptive Nonzero Allocation}

\paragraph{Test setting}
We compare the standard adaptive IBEX-SPAI and RL-SPAI with uniform variants that retain only the initial column limit~\eqref{eq:allo_uniform} without further reallocation.
All preconditioners are evaluated with unrestarted GMRES.

\begin{figure}[t!]
    \centering
    \includegraphics[width=0.9\linewidth]{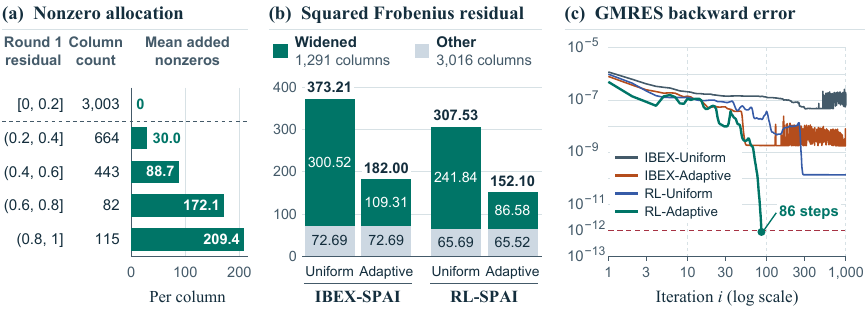}
    \caption{Effect of adaptive nonzero allocation on \texttt{Schenk\_IBMNA/c-26}. (a)~Mean nonzeros added after round~1, grouped by first-round column residual norm. (b)~Contributions to the squared Frobenius residual $\|I - \hat{A}\hat{M}\|_{\mathsf{F}}^2$ from columns receiving extra nonzeros (Widened) and the remaining columns (Other). (c)~Unrestarted GMRES backward-error ($\eta_i$) curves, where the dashed line marks the tolerance $\eta_{\mathrm{tol}} = 10^{-12}$ in~\eqref{eq:normwise_bw_error}.}
    \label{fig:c26_allocation}
\end{figure}

\paragraph{Results and analysis}
As shown in Figures~\ref{fig:c26_allocation}(a) and~\ref{fig:c26_allocation}(b), adaptive allocation assigns additional nonzeros to unconverged columns according to their residual norms, substantially reducing their contributions to the squared Frobenius residual.
Consequently, unrestarted GMRES fails to converge with uniform RL-SPAI, whereas with adaptive RL-SPAI it converges in $86$ iterations, as illustrated in Figure~\ref{fig:c26_allocation}(c).
This confirms that allocating more nonzeros to harder subproblems provides greater potential for RL refinement and can markedly improve the quality of the resulting preconditioner.

\subsubsection{Learning Behavior in Stage~II}
\begin{figure}[t!]
    \centering
    \includegraphics[width=0.9\linewidth]{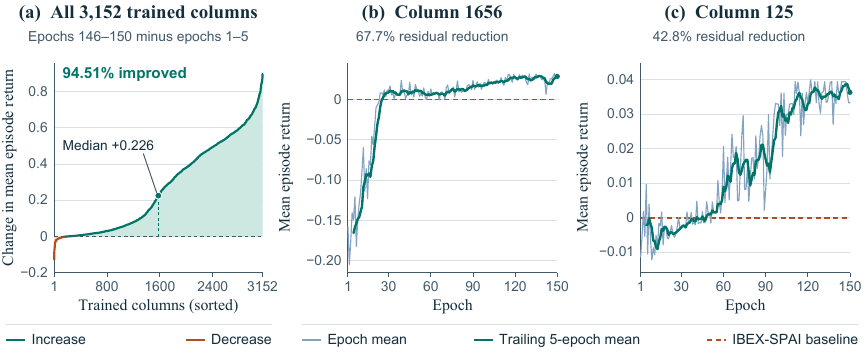}
    \caption{Mean episode returns during Stage~II training on \texttt{Schenk\_IBMNA/c-26}. (a)~Change in mean episode return from epochs~$1$--$5$ to~$146$--$150$ across all $3{,}152$ trained columns, sorted in ascending order. (b,c)~Training trajectories of two individual agents, where the percentages above the curves indicate the final reductions in column residual norm relative to IBEX-SPAI.}
    \label{fig:c26_learning}
\end{figure}

To verify whether the RL agents learn better policies rather than merely benefiting from retaining the best pattern in Algorithm~\ref{alg:rl_spai}, we examine the mean episode return~\eqref{eq:reward} directly during training.
As shown in Figure~\ref{fig:c26_learning}(a), $94.51\%$ of the trained columns achieve a higher mean episode return in epochs~$146$--$150$ than in epochs~$1$--$5$, demonstrating effective policy learning.
Figures~\ref{fig:c26_learning}(b) and~\ref{fig:c26_learning}(c) further illustrate the training trajectories of two individual agents, whose mean returns rise from negative values and remain above the IBEX-SPAI baseline.

\subsection{Pattern Generalization to Shifted Systems}\label{sec:shifted_systems}
Linear systems of the form $(A - \lambda I)x = b$ arise widely in shift-and-invert methods, such as contour-integral eigensolvers~\cite{kestyn2016feast,polizzi2009feast}.
Here we examine whether our sparsity patterns constructed for~$A$ generalize to such shifted systems.

\paragraph{Test setting}
We select eight equally spaced shifts $\lambda = r e^{\pm \mathrm{i} j \pi / 8}$ ($j \in \{1, 3, 5, 7\}$) on the circle of radius $r = 0.1$ centered at the origin.
Since $A$ and $b$ are real, conjugate symmetry allows us to consider only the four upper-half-plane systems.
All systems are solved using unrestarted GMRES in complex double precision.
For each shift, IBEX-Frozen and RL-Frozen directly apply the preconditioners constructed for~$A$, whereas IBEX-Refit and RL-Refit keep only the corresponding sparsity patterns and recompute the nonzero values via static SPAI (Algorithm~\ref{alg:static_spai}).

\begin{figure}[t!]
    \centering
    \includegraphics[width=0.8\linewidth]{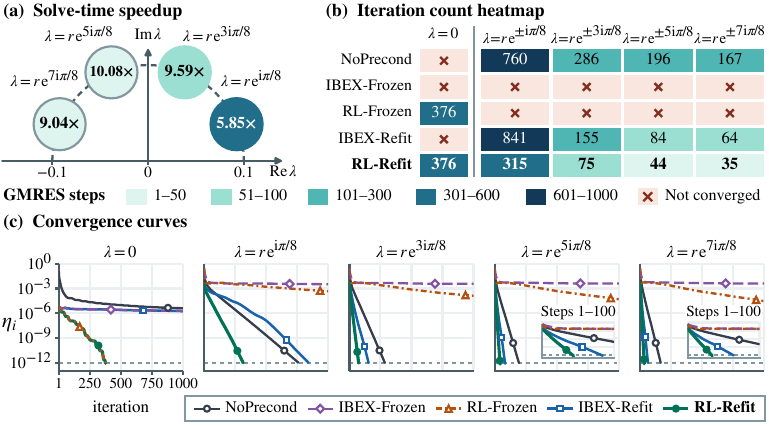}
    \caption{Unrestarted GMRES results on \texttt{Dziekonski/gsm\_106857} ($n = 589{,}446$, $\nnz(A) = 21{,}758{,}924$) for $(A - \lambda I)x = b$ with $r = 0.1$. (a)~Solve-time speedup of RL-Refit over unpreconditioned GMRES, with circle shading indicating RL-Refit iterations. (b)~Iteration count heatmap. (c)~Backward-error ($\eta_i$) curves.}
    \label{fig:shifted_gsm}
\end{figure}

\paragraph{Results and analysis}
Figure~\ref{fig:shifted_gsm} shows that RL-SPAI solves the challenging unshifted system ($\lambda = 0$), whereas RL-Frozen fails at every shift.
This indicates that the shifted systems differ significantly from the original one.
Nevertheless, the sparsity patterns produced by our methods remain effective.
In particular, RL-Refit achieves the best performance in every case, yielding $5.85\times$--$10.08\times$ solve-time speedups over unpreconditioned GMRES.

\section{Conclusions}\label{sec:conclusion}

In this paper, we first developed IBEX-SPAI, an algebraic SPAI algorithm that eliminates the evaluation bottleneck of the exact residual-reduction criterion and provides a reliable mechanism for adaptive nonzero budget allocation.
To move beyond greedy augmentation, we built on this foundation and proposed RL-SPAI, a two-stage, algorithm-agnostic reinforcement learning framework.
By embedding exact residual reductions into a lightweight MDP, it makes parallel training of RL agents computationally tractable.
Numerical experiments demonstrate that IBEX-SPAI outperforms GH-SPAI at comparable or lower setup cost, while RL-SPAI further improves upon IBEX-SPAI and achieves better overall performance than both classical and GNN-based preconditioners.
Moreover, the resulting sparsity patterns generalize effectively to shifted linear systems.

However, RL-SPAI still holds potential for higher construction efficiency.
Meanwhile, a gap remains between the Frobenius-norm surrogate objective and the ultimate goal of accelerating Krylov methods.
To address the former, setup overhead can be reduced by combining implementation optimizations, systematic hyperparameter tuning, more efficient RL algorithms, and cross-column policy sharing.
For the latter, future work will explore reward designs that incorporate spectral information or solver convergence feedback to bridge this gap.

\section*{Acknowledgments}
We thank Weiguo Gao, Volker Mehrmann, Yiwen Sun, and Ke Wei for helpful
discussions.

\Urlmuskip=0mu plus 1mu\relax
\bibliographystyle{abbrvurl}
\bibliography{references}

\end{document}